\documentclass[letterpaper,10pt,conference]{ieeeconf}
\IEEEoverridecommandlockouts
\usepackage{fontspec}
\usepackage{url}
\usepackage{graphicx}
\usepackage{amsmath,amssymb}
\usepackage{array,booktabs}
\usepackage{xcolor}
\usepackage{tikz}

\title{\LARGE\bf Beyond Motion Priors:\\Adversarial Force Priors for Generalizable Humanoid Parkour}
\author{%
  Haizhou Wang$^{1,2,\ast}$, Yiting He$^{1,2,\ast}$,
  Chaoyue Xing$^{2,3}$, Cailan Ling$^{1,2}$,\\
  Yulong Fu$^{1}$, Daqi Liu$^{2}$,
  Yiding Ji$^{1,\dagger}$, Chencheng Dong$^{1,\dagger}$%
  \thanks{\raggedright $^{1}$The Hong Kong University of Science and Technology (Guangzhou).\enspace
    $^{2}$AgiBot.\enspace $^{3}$The Australian National University.}%
  \thanks{$^{\ast}$Equal Contributions\quad $^{\dagger}$Corresponding authors}%
}
\makeatletter
\renewcommand{\fnum@figure}{Fig.~\thefigure}
\IEEEaftertitletext{%
\vspace{-\baselineskip}
\begin{minipage}{\textwidth}
\centering
\includegraphics[width=\linewidth]{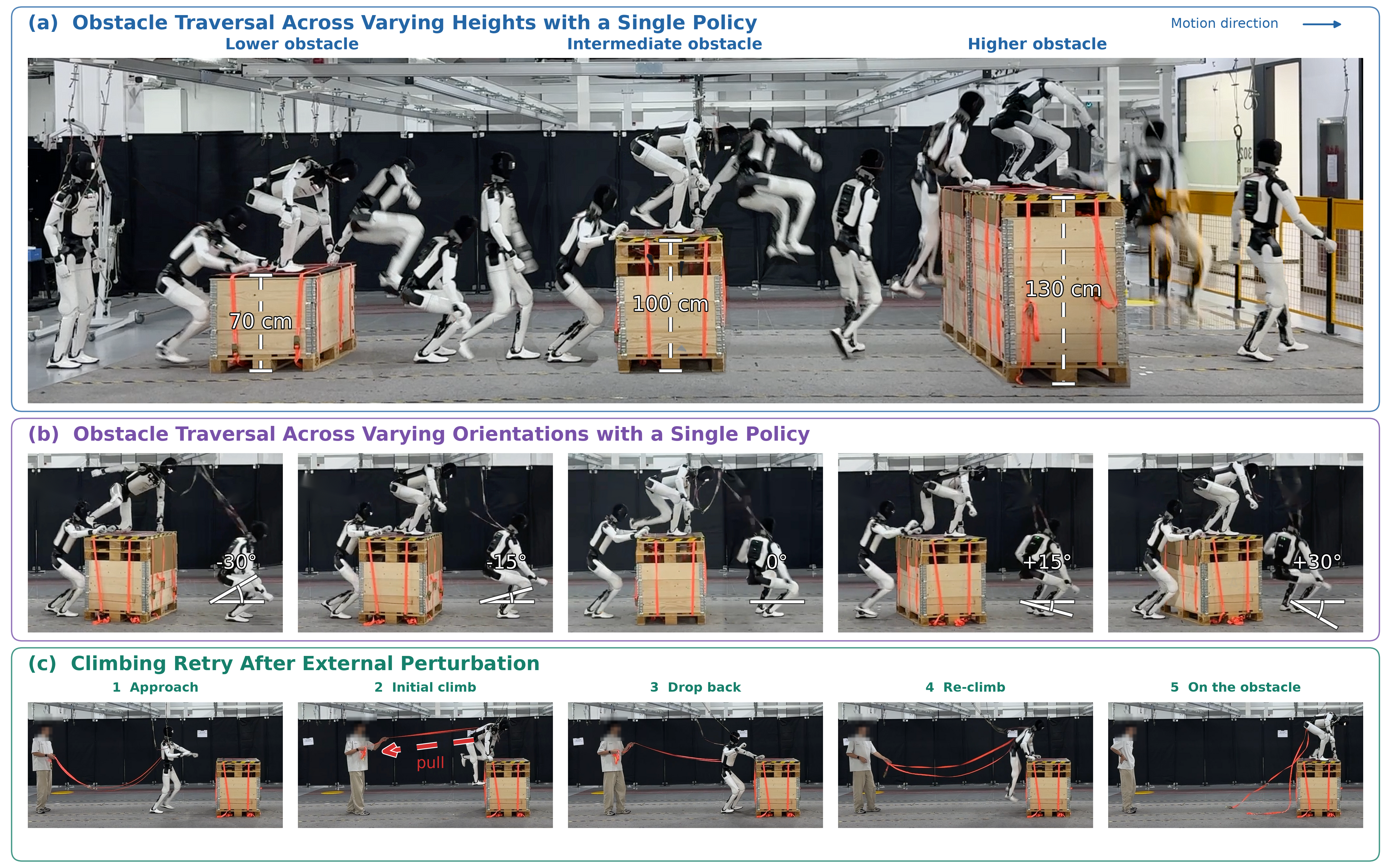}
\def\@captype{figure}
\caption{Real-world obstacle traversal and retry by the A3 Ultra humanoid robot. (a) The same policy traverses obstacles of $70$, $100$, and $130\,\mathrm{cm}$ in height. (b) Obstacle traversal at yaw angles of $-30^\circ$, $-15^\circ$, $0^\circ$, $+15^\circ$, and $+30^\circ$. (c) After being pulled backward by a rope, the robot re-establishes contact and climbs onto the obstacle.}
\label{fig:teaser}
\end{minipage}%
}
\makeatother
\begin{document}
\maketitle
\thispagestyle{empty}
\pagestyle{empty}

\begin{abstract}
Humanoid parkour requires coordinated whole-body motion and precise physical interaction with obstacles. Existing motion-tracking approaches can reproduce complex parkour skills, but rely on paired motion--obstacle references whose limited coverage restricts adaptation to new obstacle conditions. Adversarial Motion Priors (AMP) avoid explicit reference tracking by regularizing policy behavior with a motion discriminator. However, because AMP primarily models kinematic motion without explicitly capturing robot--environment interaction, we find that motion priors alone provide insufficient guidance for reliable contact-rich parkour. To address this limitation, we propose \textbf{Adversarial Force Priors (AFP)}, a force-aware learning framework that complements the kinematic motion prior with an interaction prior capturing full-body contact forces and the resulting body dynamics. Starting from a single retargeted parkour demonstration, we execute the motion in physics simulation to obtain contact forces and body accelerations. Two obstacle-conditioned discriminators then separately model kinematic motion and interaction dynamics, providing complementary adversarial rewards for policy learning. Combined with task rewards, these priors enable a single visuomotor policy to adapt its motion and interaction strategy to perceived obstacles without tracking the demonstration. At deployment, the policy requires only proprioception, depth observations, and velocity commands, without reference motions or force measurements. Simulation and real-world experiments demonstrate autonomous transitions between locomotion and parkour. The same policy achieves a $95\%$ real-world success rate over $20$ trials across four boundary conditions spanning obstacle heights of $70$--$130\,\mathrm{cm}$ and yaw angles up to $\pm30^\circ$.
\end{abstract}

\section{Introduction}

Humanoid parkour requires whole-body coordination and physical interaction to traverse obstacles that cannot be crossed by walking alone. Learning these behaviors from scratch is challenging because high-dimensional action spaces, coupled dynamics, and complex contacts make exploration difficult and demand carefully designed rewards. Human motion demonstrations offer examples of coordinated movement and environment interaction~\cite{peng2018deepmimic,peng2021amp}, providing priors that guide reinforcement learning toward natural parkour behaviors and ease exploration.

Existing approaches commonly leverage human demonstrations through reference motion tracking~\cite{peng2018deepmimic}. Recent methods such as OmniRetarget~\cite{yang2025omniretarget} and MeshMimic~\cite{zhang2026meshmimic} improve this paradigm by aligning reference motions with terrain geometry and contact constraints, producing high-quality motion--terrain pairs for downstream tracking. Perceptive parkour methods such as PHP~\cite{wu2026perceptive} further expand this idea by using motion matching to construct diverse terrain-conditioned reference trajectories and then distilling multiple motion-tracking policies into a unified visuomotor controller. While effective, these methods still rely on reference trajectories to specify the desired behavior. As a result, the learned policy is largely limited by the coverage of the paired motion--terrain data and may struggle when encountering terrain conditions that require behaviors absent from the reference set. This motivates using human motion priors to guide policy learning across diverse terrain geometries without requiring explicit motion--terrain pairs.

AMP~\cite{peng2021amp} address this need by using motion demonstrations to define a distributional motion prior rather than a reference trajectory to be explicitly followed. The policy therefore does not require a terrain-matched motion as input: task rewards and environment observations determine which behavior to execute, while the adversarial prior encourages the resulting motion to remain consistent with the demonstrated motion distribution. This decouples motion demonstrations from specific terrain conditions, allowing the same motion prior to be reused across different terrains without constructing paired motion--terrain references. However, we find that vanilla AMP alone is insufficient for reliable contact-rich parkour, suggesting that kinematic motion priors from motion demonstrations provide limited guidance on how the robot should physically interact with obstacles.

To provide explicit guidance on physical interaction, we introduce a \textbf{force-centric interaction representation} for contact-rich humanoid parkour. We characterize the interaction at multiple key body links using the direction and magnitude of their environment contact forces, together with the resulting linear and angular accelerations. This representation captures how interaction forces are distributed across the body and how the robot dynamically responds to them.

Building on this representation, we propose \textbf{AFP}, a force-aware adversarial learning framework for perceptive humanoid parkour. Starting from only a single retargeted parkour demonstration, we execute the reference motion with a tracking policy in physics simulation to augment it with interaction forces and body dynamics. These dynamics-augmented signals are then used to learn two complementary adversarial priors: a kinematic motion prior for human-like whole-body motion and a force prior for environment interaction. Combined with task rewards and curriculum learning, AFP allows the policy to explore effective parkour behaviors without explicitly tracking the reference trajectory or constructing additional motion--terrain pairs. Despite being trained from only one parkour demonstration, the resulting visuomotor policy can adapt to substantial variations in obstacle position, orientation, and height, while autonomously transitioning between regular locomotion and hand-assisted traversal. At deployment, the policy requires only proprioception, depth observations, and velocity commands.

Our contributions are threefold:
\begin{enumerate}
\item We introduce a \textbf{force-centric interaction representation} for contact-rich humanoid parkour, using full-body contact forces and body accelerations to characterize interaction dynamics.
\item We propose \textbf{AFP}, which combines separate motion and force priors with task-driven reinforcement learning, enabling a single perceptive policy to discover parkour behaviors without requiring paired motion--terrain references or explicit trajectory tracking.
\item We validate AFP extensively in both simulation and the real world. The learned policy autonomously transitions between regular locomotion and parkour, and robustly generalizes across variations in obstacle height, obstacle orientation, and robot approach trajectories. We further demonstrate successful deployment on a physical humanoid robot under these variations.
\end{enumerate}

\begin{figure*}[t]
\centering
\definecolor{frameworkborder}{RGB}{120,140,165}
\begin{tikzpicture}
\node[inner sep=0pt, outer sep=0pt] (framework) {
  \includegraphics[width=\dimexpr\textwidth-1pt\relax]{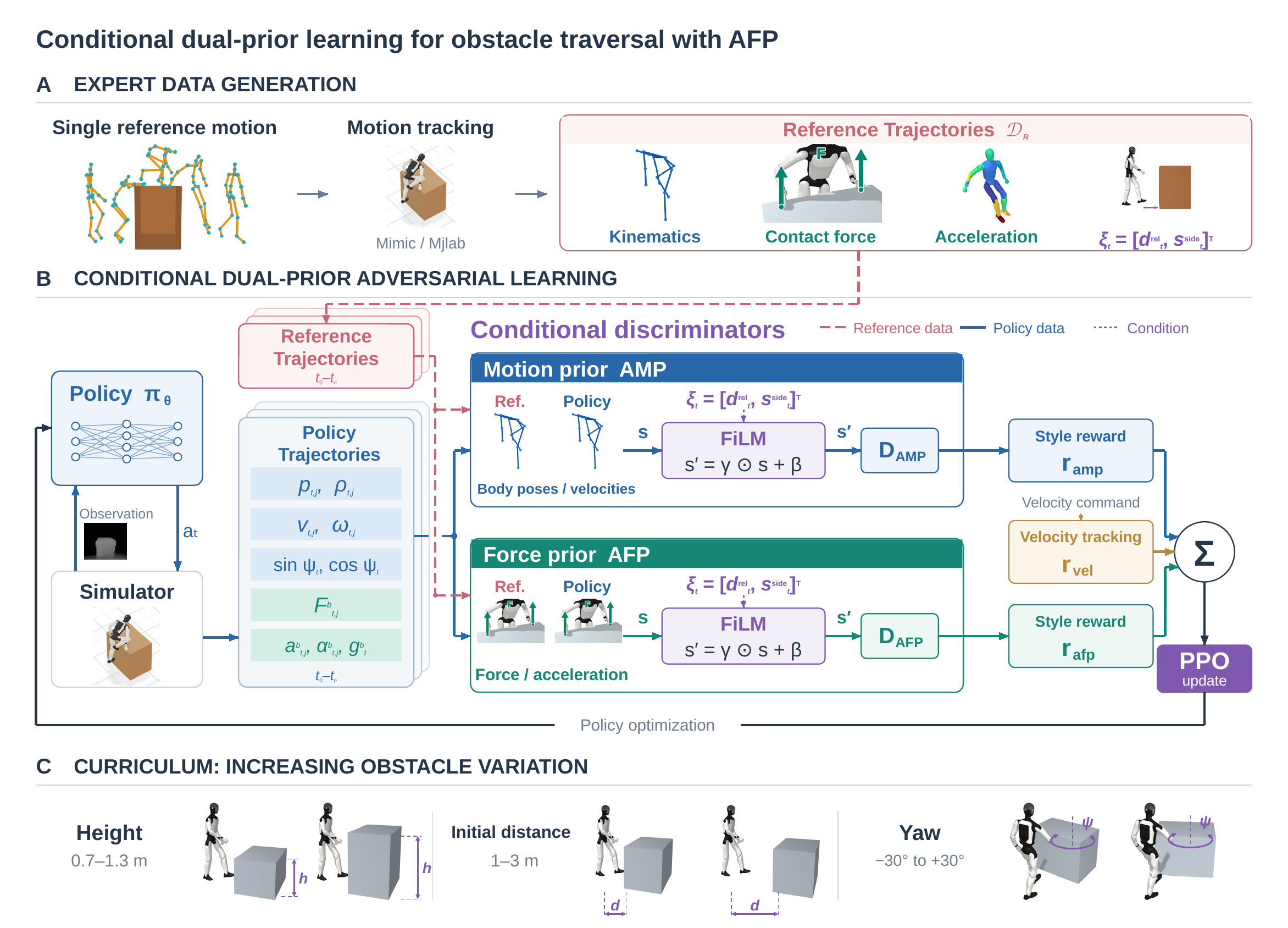}};
\draw[frameworkborder, line width=0.5pt, rounded corners=5pt] (framework.south west) rectangle (framework.north east);
\end{tikzpicture}
\caption{AFP overview. Stage 1 tracks a single retargeted motion in simulation to construct dynamics-augmented reference trajectories. Stage 2 trains a visuomotor policy with obstacle-conditioned AMP and AFP priors, task rewards, and curriculum learning. Dashed and solid arrows denote reference and policy data; force arrows show box-on-hand normal forces.}
\label{fig:framework}
\end{figure*}

\section{Related Work}
\subsection{Mimic-Based Humanoid Motion Tracking}
Motion imitation transfers human demonstrations into physically executable humanoid skills. DeepMimic~\cite{peng2018deepmimic}, BeyondMimic~\cite{liao2026beyondmimic}, and SONIC~\cite{luo2026sonic} reproduce dynamic whole-body motions from kinematic references, while KungFuBot~\cite{xie2026kungfubot} targets highly dynamic humanoid skills. InterMimic~\cite{xu2025intermimic} studies physics-based whole-body human--object interaction control, and physics-aware human motion synthesis further models human--scene interactions in dynamic environments~\cite{xing2026interphys}. In contrast, our method uses offline tracking only to construct dynamics-augmented references and learns obstacle-conditioned parkour without reference motions at deployment. OmniRetarget~\cite{yang2025omniretarget} preserves human--scene interactions during motion retargeting, and MeshMimic~\cite{zhang2026meshmimic} further combines motion and scene reconstruction to reduce contact artifacts. Deep Whole-body Parkour~\cite{zhuang2026deep} integrates depth perception into motion tracking to adapt reference execution to environmental and initial-pose variations, but still requires future motion references during deployment. Our framework uses motion tracking only offline, while the deployed policy performs approach, parkour, and recovery from proprioception, depth, and velocity commands without motion references or phase variables.

\subsection{Perceptive Locomotion and Parkour}
Multi-expert distillation consolidates locomotion and whole-body skills into a unified perceptive policy. PIE~\cite{luo2024pie} studies legged parkour with an implicit--explicit learning framework. Robot Parkour Learning~\cite{zhuang2023robot} and Extreme Parkour~\cite{cheng2024extreme} learn vision-based obstacle traversal for legged robots. Perceptive Humanoid Parkour~\cite{wu2026perceptive} uses motion matching to construct long-horizon references, trains motion-tracking experts, and distills them into a depth-based policy using DAgger and RL. Light-Loco-Parkour~\cite{chen2026light} and Parkour in the Wild~\cite{rudin2025parkour} similarly use multi-expert distillation for agile locomotion and parkour. Learning Vision-Based Bipedal Locomotion~\cite{duan2024learning} and BeamDojo~\cite{wang2025beamdojo} target challenging terrain and sparse footholds, respectively, with foot-centric locomotion. Complementary work studies humanoid ground adaptability~\cite{dong2022adaptability}, human-inspired compliant biped control~\cite{huang2022resistant}, motion-guided optimization of running-robot legs~\cite{dong2023swift}, and predictive disturbance handling in transformable bipedal systems~\cite{dong2025concept}. DPL~\cite{sun2026dpl} studies depth-only perceptive humanoid locomotion through terrain reconstruction, while Perceptive Internal Model~\cite{long2025learning} studies perceptive humanoid locomotion with an internal model. OmniContact~\cite{yu2026omnicontact} composes loco-manipulation meta-skills through contact-flow modeling. In contrast, AFP uses a single policy and adversarial force prior to learn contact-rich traversal and recovery without an explicit skill-composition mechanism. We avoid the multi-stage pipelines of perceptive parkour methods by directly training one visuomotor policy with task rewards and adversarial priors, without motion matching, action-level expert supervision, policy distillation, or a separate transition module. The resulting policy continuously performs velocity tracking, obstacle traversal, and locomotion recovery.

\subsection{Adversarial Priors for Perceptive Humanoid Control}
AMP~\cite{peng2021amp} combines task learning with adversarial matching of kinematic motion distributions and has been applied to perceptive locomotion, as demonstrated by Hiking in the Wild~\cite{zhu2026hiking}. Context-Aware Motion Priors~\cite{mo2026learning} adapt motion priors to task contexts by learning context--motion compatibility and reweighting reference supervision. ADP~\cite{lee2026adp} extends adversarial regularization to dynamics features, including centroidal momentum and foot contact forces, primarily for foot-based locomotion and perturbation recovery. Our work extends dynamics-aware adversarial learning to highly dynamic whole-body parkour, using whole-body force patterns to guide multi-contact interactions with the environment.

\section{Method}
\subsection{Overview and Problem Setup}
We formulate humanoid parkour under variations in obstacle height, yaw angle, and initial pose as an adversarial reinforcement-learning problem. As illustrated in Fig.~\ref{fig:framework}, a single visuomotor policy is optimized with task rewards and two adversarial priors: a motion prior (AMP) and a force prior (AFP). Their discriminators encourage the policy to match kinematic reference motion states and interaction dynamics, respectively, while task rewards drive successful parkour. The reference data are constructed by executing a motion-tracking policy on a single kinematic trajectory in physics simulation. Both reference-data collection and policy training are performed in MJLab, a MuJoCo-based simulation framework, and curriculum learning progressively expands the range of environmental variations.

Given proprioceptive observations $\mathbf o_t$, a head-mounted depth image $\mathbf I_t$, and a velocity command $\mathbf c_t$, we learn a policy $\pi_\theta$ that generates joint-position actions $\mathbf a_t$. The depth image is encoded by a CNN. During training, reference trajectories containing kinematic states and interaction dynamics provide supervision through the adversarial priors, encouraging reference-like parkour behavior when crossing tall obstacles.

\subsection{Contextual Force Trajectory Generation}
We first follow the setup of BeyondMimic~\cite{liao2026beyondmimic} and train a whole-body motion-tracking policy using a retargeted reference parkour motion. Once training is complete, the robot is reset to the first reference frame, and the policy executes the full motion in MJLab.

We execute the same motion repeatedly and record data at $50\,\mathrm{Hz}$ at synchronized control instants. The recorded quantities include joint states; rigid-body poses and velocities; three-dimensional resultant forces arising from contacts between each rigid body and the ground or box; rigid-body linear and angular accelerations; the projected gravity vector at the root; and the obstacle-relative position condition. These data form the dynamics-augmented reference trajectory set $\mathcal D_R$. The recorded files contain data for all $32$ rigid bodies (links) in the robot model. During training, we select $13$ key links following BeyondMimic~\cite{liao2026beyondmimic} to construct the discriminator features. Walking and standing reference clips on both sides of the obstacle are also included in the training data.

For each key rigid body, we retain the resultant contact force exerted by the environment on that body, the linear-acceleration sensor reading at the rigid-body frame origin, and its angular acceleration. All vectors are rotated from the world frame into a common body frame. This transformation changes only the coordinate axes in which the vectors are expressed: it neither subtracts the body velocity or acceleration nor shifts the measurement point. The single-frame AFP feature is
\begin{equation}
\boldsymbol\phi^{\mathrm{afp}}_t=
\left[
\begin{aligned}
&\{\mathbf F^b_{t,j}\}_{j=1}^{K},
\{\mathbf a^b_{t,j}\}_{j=1}^{K},\\
&\{\boldsymbol\alpha^b_{t,j}\}_{j=1}^{K},
\mathbf g^b_t
\end{aligned}
\right]\in\mathbb R^{120},
\label{eq:afp-feature}
\end{equation}
where $K=13$ denotes the number of selected key robot links, and the superscript $b$ denotes body-frame coordinates: force and acceleration use the torso frame, while $\mathbf g^b_t$ uses the root frame. Here, $\mathbf F^b_{t,j}$ is the resultant contact force exerted by the environment on body $j$, retaining both its direction and magnitude. The vectors $\mathbf a^b_{t,j}$ and $\boldsymbol\alpha^b_{t,j}$ denote its linear and angular acceleration readings, respectively, and $\mathbf g^b_t$ is the projected gravity. Together, force and acceleration characterize the contact loads and the resulting body dynamics. The selected body parts and coordinate, force-sign, and gravity conventions are summarized in the Appendix.

As illustrated in Fig.~\ref{fig:contact-sequence}, hand contacts near the same box edge can produce different reaction-force directions, which binary contact labels do not distinguish.

\begin{figure}[t]
\centering
\includegraphics[width=\columnwidth]{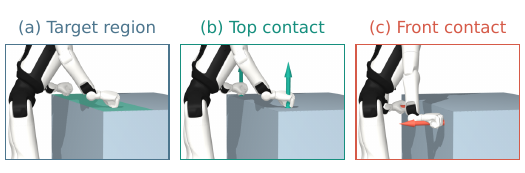}
\caption{Contact location and normal-force direction. (a) Target contact region. (b,c) Top and front contacts produce upward and backward normal reactions, respectively. Arrows illustrate box-on-hand normal forces, not measured resultant forces; (c) uses a constructed pose.}
\label{fig:contact-sequence}
\end{figure}

Following standard AMP~\cite{peng2021amp}, the kinematic input contains the positions, orientations, linear velocities, and angular velocities of the key rigid bodies, together with the body yaw:
\begin{equation}
\boldsymbol\phi^{\mathrm{amp}}_t=
\left[
\{\mathbf p_{t,j},\boldsymbol\rho_{t,j},
\mathbf v_{t,j},\boldsymbol\omega_{t,j}\}_{j=1}^{K},
\sin\psi_t,\cos\psi_t
\right]\in\mathbb R^{171},
\label{eq:amp-feature}
\end{equation}
where $t$ is the control step and $j$ indexes the $K$ key rigid bodies. For body $j$, $\mathbf p_{t,j}$ is its position, $\boldsymbol\rho_{t,j}$ its orientation quaternion, $\mathbf v_{t,j}$ its linear velocity, and $\boldsymbol\omega_{t,j}$ its angular velocity. These body-state quantities are expressed in a common body frame, while $\psi_t$ denotes the body yaw in the world frame. The AMP and AFP features are normalized independently using statistics from the primary parkour reference data and clipped to $[-5,5]$.

\subsection{Adversarial Force Prior}
Unlike periodic motions such as level-ground walking, parkour exhibits motion and contact patterns that change by phase as the robot moves relative to the obstacle. Unconditional distribution matching over local state windows mixes samples from different phases, making it difficult for a discriminator to identify the motion and force patterns appropriate for the current phase.

We use a dual-discriminator architecture. The final policy reward combines the task reward with adversarial motion and force rewards from AMP and AFP, respectively. AMP provides a standard kinematic motion prior. AFP captures full-body contact forces and the resulting body dynamics, and its discriminator evaluates the dynamic responses represented by resultant contact forces and rigid-body accelerations. Both discriminators are conditioned on the robot's axial position relative to the obstacle and the side of the obstacle, and apply feature-wise linear modulation (FiLM) before their features enter the discriminator backbone.

\textbf{Obstacle-relative position condition.}
To provide the discriminators with spatial context for the parkour phase, let $x_t^{\mathrm{root}}$ and $x_b$ denote the world $X$-coordinates of the robot root and the box center, respectively, expressed relative to the same environment origin, and let $l_b$ be the nominal box length. Defining $p_t=x_t^{\mathrm{root}}-x_b$ as the root's axial coordinate relative to the box center, we compute
\begin{equation}
\begin{aligned}
d_t^{\mathrm{rel}}&=|p_t|-l_b/2,\\
s_t^{\mathrm{side}}&=
\begin{cases}
+1,&p_t<0,\\
-1,&p_t\ge0,
\end{cases}\\
\boldsymbol\xi_t&=[d_t^{\mathrm{rel}},s_t^{\mathrm{side}}]^{\mathsf T}.
\end{aligned}
\label{eq:relative-position-condition}
\end{equation}
A positive $d_t^{\mathrm{rel}}$ indicates that the root is outside the nominal axial extent of the box, whereas a negative value indicates that it lies within this extent. The variable $s_t^{\mathrm{side}}$ distinguishes the approach and departure sides. This condition encodes parkour progress rather than the true distance from the robot to the boundary of a rotated box; complete obstacle geometry is provided to the policy through the depth image.

\textbf{Feature-wise Linear Modulation.}
Expert samples are drawn from the dynamics-augmented reference dataset $\mathcal D_R$ constructed in the preceding stage, while policy samples are collected from online interactions with the current policy. Both are organized into short temporal windows of length $H$. For $k\in\{\mathrm{AMP},\mathrm{AFP}\}$, a conditioning network $\mathcal F_k$ generates FiLM parameters from the relative-position condition at every time step in a window and modulates the corresponding features:
\begin{equation}
\begin{aligned}
(\boldsymbol\gamma_i^k,\boldsymbol\beta_i^k)
&=\mathcal F_k(\boldsymbol\xi_i),\\
\mathbf s_i^{\prime k}
&=\boldsymbol\gamma_i^k\odot\mathbf s_i^k
+\boldsymbol\beta_i^k,\\
D_t^k
&=\mathcal D_k\!\left(\mathbf s_{t-H+1:t}^{\prime k}\right),\\
\mathbf s_{t-H+1:t}^{\prime k}
&=[\mathbf s_{t-H+1}^{\prime k},\ldots,\mathbf s_t^{\prime k}].
\end{aligned}
\label{eq:conditional-discriminator}
\end{equation}
Here, $\mathbf s_i^k$ is the input feature at frame $i$, $\mathbf s_i^{\prime k}$ is its FiLM-modulated feature, $\mathbf s_{t-H+1:t}^{\prime k}$ is its temporal concatenation, and $D_t^k$ is the discriminator score. Each discriminator is trained as a binary classifier with reference windows as positive samples and policy windows as negative samples, together with gradient and weight regularization. Each branch provides the prior reward
\begin{equation}
r_t^k=-\log\!\left(1-D_t^{k,\pi}\right).
\label{eq:prior-reward}
\end{equation}
Both priors impose soft constraints on short-horizon distributions and do not require the policy to reproduce the reference motion or contact forces frame by frame.

\subsection{Visuomotor Policy Learning}
We use reinforcement learning to train a single visuomotor policy for velocity-command tracking and obstacle traversal. The policy is optimized with PPO using task rewards together with the AMP and AFP prior rewards.

\textbf{Observation.}
The proprioceptive history contains the torso angular velocity, relative joint positions, joint velocities, previous action, and root projected gravity, with $10$ frames retained for each quantity. The current velocity command is $\mathbf c_t=(v_x^{\mathrm{cmd}},\omega_z^{\mathrm{cmd}})$. After metric-range clipping and normalization to $[0,1]$, the depth image is encoded into a $16$-dimensional feature by a three-layer CNN with global average pooling. This feature is concatenated with the normalized proprioceptive history and command and passed to the actor MLP to predict the Gaussian policy mean. Actions are sampled during training, while the mean action is used at deployment. Actions are scaled per joint and added to the default pose to obtain position-control targets. The critic receives the noise-free proprioceptive history, an additional history of torso linear velocities, the command, and the depth image, which is processed by a separate CNN encoder.

\textbf{Reward.}
Velocity commands are generated from a target point behind the box, with stop commands interspersed during training. The task reward comprises linear- and yaw-velocity tracking, as well as regularization terms for stance, action changes, joint-limit violations, self-collisions, and yaw commands:
\begin{equation}
r_{\mathrm{task},t}
=w_v r_{v,t}+w_\omega r_{\omega,t}
+\sum_j w_jr_{j,t},
\label{eq:task-reward}
\end{equation}
where $j$ indexes the regularization terms listed above.
The velocity terms take the form $r=\exp(-e/\sigma^2)$. The linear- and yaw-velocity errors are $e_{v,t}=(v_x^{\mathrm{cmd}}-v_x^w)^2+(v_y^w)^2$ and $e_{\omega,t}=(\omega_z^{\mathrm{cmd}}-\omega_z^{\mathrm{root}})^2$, respectively. Yaw-command regularization is enabled only when the robot is not in contact with the box. During contact, the yaw target is set to zero and the tolerance of the yaw term is relaxed, preventing strict heading tracking from interfering with support and traversal. The weights and kernel widths are listed in Table~\ref{tab:method-config}. PPO maximizes the discounted return of the total reward
\begin{equation}
r_t=\Delta t\,r_{\mathrm{task},t}
+\lambda_D\left(r_t^{\mathrm{amp}}+r_t^{\mathrm{afp}}\right).
\label{eq:total-reward}
\end{equation}
Here, $r_t^{\mathrm{amp}}$ and $r_t^{\mathrm{afp}}$ are the adversarial rewards in Eq.~\ref{eq:prior-reward} from the motion and force discriminators, respectively. The task reward is scaled by the control period, and the two prior rewards are summed with equal weights. After each sampling iteration, we first update PPO and then update both discriminators using valid reference and policy windows from that iteration.

\textbf{Curriculum.}
We adopt a two-stage curriculum. In the first stage, the box is widened and the prior weight is increased to learn basic parkour, forcing the robot to traverse the box rather than bypass it. In the second stage, we jointly vary the initial distance between the robot and obstacle, the box height, and the box yaw angle. Each dimension progresses through discrete difficulty levels independently. A dimension advances to the next level when its recent success rate at the current level exceeds $80\%$. The network and training configurations are summarized in Table~\ref{tab:method-config}.

\begingroup
\providecommand{\tablename}{Table}
\renewcommand{\tablename}{Table}
\begin{table}[!t]
\centering
\caption{Network and training configuration.}
\label{tab:method-config}
\small
\setlength{\tabcolsep}{4pt}
\renewcommand{\arraystretch}{1.08}
\begin{tabular}{@{}>{\raggedright\arraybackslash}p{0.44\columnwidth}>{\raggedright\arraybackslash}p{\dimexpr0.56\columnwidth-8pt\relax}@{}}
\toprule
Parameter & Value \\
\midrule
\multicolumn{2}{@{}l@{}}{\textbf{Policy}} \\
Proprioceptive history & $10$ frames \\
Control period & $20\,\mathrm{ms}$ \\
Actor / critic 1-D input & $932$ / $962$ dimensions \\
Depth resolution & $45\times45$ \\
Depth clipping & $[0.2,3.0]\,\mathrm{m}$ \\
CNN channels & $(8,16,16)$ \\
CNN kernels & $(5,3,3)$ \\
CNN strides & $(2,2,1)$ \\
Actor / critic MLP & $(512,256,128)$, ELU \\
\midrule
\multicolumn{2}{@{}l@{}}{\textbf{Discriminators}} \\
Key rigid bodies & $13$ \\
AMP / AFP features & $171$ / $120$ dimensions \\
Temporal window $H$ & $5$ frames \\
FiLM network & $(2,32,2d_k)$, Swish \\
Backbone MLP & $(512,256,128)$, ReLU \\
\midrule
\multicolumn{2}{@{}l@{}}{\textbf{Rewards}} \\
Prior weight $\lambda_D$ & $0.125$ (stage 1); $0.04$ (stage 2) \\
Tracking weights & $w_v=w_\omega=2$ \\
Linear width $\sigma_v$ & $1.0\,\mathrm{m/s}$ \\
Yaw width $\sigma_\omega$ (rad/s) & $1.0$ (normal) \\
& $5.0$ (box contact) \\
Yaw-command weight & $-1$ \\
Stance weight & $-0.1$ \\
Action-change weight & $-0.1$ \\
Joint-limit weight & $-10$ \\
Self-collision weight & $-10$ \\
\midrule
\multicolumn{2}{@{}l@{}}{\textbf{Curriculum}} \\
Varied quantities & Initial distance, box height, yaw \\
Promotion threshold & $80\%$ success \\
\bottomrule
\end{tabular}
\par\smallskip
\begin{minipage}{\columnwidth}
\raggedright
$d_k$: single-frame feature dimension of branch $k$.
Depth resolution is shared by training and deployment.
\end{minipage}
\end{table}
\endgroup

\section{Experiments}
\begin{table*}[!t]
\centering
\caption{Qualitative comparison of capabilities and workflows.}
\label{tab:method-comparison}
\small
\begin{tabular*}{\textwidth}{@{\extracolsep{\fill}}lcccccc@{}}
\hline
Method & \shortstack{Geometric\\generalization\\(single policy)} & \shortstack{Whole-body\\parkour} & \shortstack{No per-frame\\motion reference} & \shortstack{No expert\\distillation} & \shortstack{Failure\\retry} & \shortstack{No dedicated\\transition handling} \\
\hline
Hiking~\cite{zhu2026hiking} & $\checkmark$ & $\times$ & $\checkmark$ & $\checkmark$ & $\checkmark$ & $\checkmark$ \\
OmniRetarget~\cite{yang2025omniretarget} & $\times$ & $\checkmark$ & $\times$ & $\checkmark$ & $\times$ & $\checkmark$ \\
PHP~\cite{wu2026perceptive} & $\checkmark$ & $\checkmark$ & $\checkmark$ & $\times$ & $\times$ & $\times$ \\
\textbf{AFP (ours)} & $\checkmark$ & $\checkmark$ & $\checkmark$ & $\checkmark$ & $\checkmark$ & $\checkmark$ \\
\hline
\end{tabular*}
\end{table*}

We evaluate the same policy under varying obstacle conditions in simulation and on hardware, and compare the effects of different interaction features through ablation studies.

\subsection{Experimental Setup}
We use the A3 Ultra, a full-size humanoid robot with a height of $173\,\mathrm{cm}$ and $31$ degrees of freedom. We train the policy in MJLab and deploy it on hardware at $50\,\mathrm{Hz}$. The reference data contain one parkour motion over a $100\,\mathrm{cm}$ obstacle, together with forward-walking, backward-walking, and standing clips. Full AFP is trained for $20000$ iterations on two NVIDIA GeForce RTX 5090 GPUs. Training covers obstacle heights of $70$--$130\,\mathrm{cm}$, yaw angles of up to $\pm30^\circ$, and initial approach distances of $1$--$3\,\mathrm{m}$. Network, reward, and curriculum settings are listed in Table~\ref{tab:method-config}.

Policy parameters remain fixed during evaluation. Each test varies only obstacle height, yaw, or initial approach distance. Height tests use a yaw of $0^\circ$, whereas yaw tests use a height of $100\,\mathrm{cm}$; all other conditions remain unchanged. Each episode has an $18\,\mathrm{s}$ time limit. Success requires traversing the box and landing on the opposite side, and success rates are reported as percentages of successful trials. Ablations change only the component under study, keeping reference data, policy observations, task rewards, and all other training settings fixed while matching the total discriminator parameter count. Each configuration is evaluated over $100$ episodes under the same simulation conditions.

The robot uses an Intel RealSense D457 depth camera, with the same depth-noise handling settings as PHP~\cite{wu2026perceptive}. Depth images supplied to the policy have a resolution of $45\times45$; clipping and normalization follow the procedure described in the Method section.

\subsection{Comparison with Existing Methods}
Table~\ref{tab:method-comparison} qualitatively compares control capabilities and training and deployment requirements. Geometric generalization denotes adaptation to obstacle dimensions or orientation with a fixed policy, and whole-body parkour includes support through body parts other than the feet. Dedicated transition handling refers to separate transition-trajectory generation, motion-stitching optimization, or controller switching, excluding standard retargeting and its associated smoothing. Hiking~\cite{zhu2026hiking} primarily relies on foot support; OmniRetarget~\cite{yang2025omniretarget} trains a separate policy for each reference in its platform-climbing setup; and PHP~\cite{wu2026perceptive} obtains a unified visuomotor policy through motion matching and expert distillation. AFP directly trains a single visuomotor policy with kinematic and force priors to perform whole-body parkour, adapt to obstacle geometry, and retry autonomously.

\subsection{Generalization and Real-World Results}
We evaluate the same policy under four conditions at the boundaries of the training height and yaw ranges, as reported in Table~\ref{tab:generalization}. Each condition includes $100$ simulation trials and $5$ hardware trials, and the table reports success rates. All simulation trials succeed across the four conditions. On hardware, there is one failure at the $130\,\mathrm{cm}$ height and no failures in the other conditions, yielding an overall success rate of $95\%$ across $20$ trials. Fig.~\ref{fig:teaser}(a,b) shows representative hardware executions at different heights and yaw angles.

\begin{table}[!ht]
\centering
\caption{Simulation and real-world traversal results under four boundary conditions.}
\label{tab:generalization}
\small
\setlength{\tabcolsep}{4pt}
\begin{tabular*}{\columnwidth}{@{\extracolsep{\fill}}cccc@{}}
\hline
Height (cm) & Yaw ($^\circ$) & Sim. (\%) & Real (\%) \\
\hline
$70$ & $0$ & $100$ & $100$ \\
$130$ & $0$ & $100$ & $80$ \\
$100$ & $-30$ & $100$ & $100$ \\
$100$ & $+30$ & $100$ & $100$ \\
\hline
\end{tabular*}
\end{table}

The policy also completes traversals from initial approach distances of $1$--$3\,\mathrm{m}$ in both simulation and on hardware, demonstrating transitions from walking to parkour.

Fig.~\ref{fig:teaser}(c) shows an autonomous retry on hardware. After being pulled backward by a rope, the robot uses the same policy to reestablish contact and jump onto the box, without resetting the environment or switching controllers. This example demonstrates retry behavior; full task success still requires traversing the box and landing on the opposite side.

\subsection{Ablation Studies}
Table~\ref{tab:ablations} compares four configurations. Success rates are measured over $100$ trials under identical fixed conditions, while the height and yaw results are measured separately; ``--'' denotes that the task was not completed. AMP-only uses only the kinematic prior; AMP + Force and AMP + Acceleration add contact forces and accelerations, respectively; and Full AFP combines forces and accelerations. Height tests fix yaw at $0^\circ$, and yaw tests use the default obstacle height.

AMP-only does not complete the task in the fixed-condition evaluation. Adding contact forces or accelerations yields success rates of $100\%$ and $80\%$, respectively, supporting the role of mechanical inputs in this task. Full AFP and AMP + Force achieve the same success rate, while Full AFP reaches a higher maximum tested height with a successful traversal. Range endpoints indicate at least one successful trial and do not establish intervals of reliable success; $\pm30^\circ$ is the yaw test limit.

\begin{table}[!ht]
\centering
\caption{Simulation ablation results.}
\label{tab:ablations}
\small
\setlength{\tabcolsep}{1pt}
\begin{tabular*}{\columnwidth}{@{\extracolsep{\fill}}lccc@{}}
\hline
Configuration & \shortstack{Success\\rate (\%)} & \shortstack{Maximum height\\generalization (cm)} & \shortstack{Successful\\yaw range} \\
\hline
Mimic & $95$ & $0$ & $0^\circ$ \\
AMP-only & $0$ & -- & -- \\
AMP + Acceleration & $80$ & $+18$ & $\pm26^\circ$ \\
AMP + Force & $100$ & $+38$ & $\pm26^\circ$ \\
Full AFP & $100$ & $+50$ & $\pm30^\circ$ \\
\hline
\end{tabular*}
\end{table}

\section{Conclusion}
We presented AFP, which represent robot--environment interaction through contact forces and rigid-body accelerations, complementing kinematic priors with interaction dynamics. Starting from a single parkour demonstration, we first extract interaction dynamics through physics simulation. These interaction dynamics provide reference supervision for a conditional force prior in the second stage. Together with a conditional kinematic prior, task rewards, and curriculum learning, this force prior guides the training of a single visuomotor policy that transitions between walking and parkour. At deployment, the policy relies only on proprioception, depth images, and velocity commands, without reference trajectories or contact-force measurements. Experiments in simulation and on the A3 Ultra robot demonstrate adaptation to the tested variations in obstacle height, yaw, and initial approach distance. Across four boundary conditions involving heights of $70$ and $130\,\mathrm{cm}$ and yaw angles of $\pm30^\circ$, the robot achieves a $95\%$ success rate over $20$ hardware trials. Ablations further support the role of force priors in this task, showing that combining kinematic and interaction-dynamics information can effectively guide humanoid parkour learning from limited demonstrations.

\appendix[Mechanical Feature Details]
\textbf{Key body parts.}
Following the key-body selection in BeyondMimic~\cite{liao2026beyondmimic}, we use $13$ body parts on A3 Ultra: the pelvis and the left and right hips, knees, ankles, shoulders, elbows, and wrists. The torso anchors the common body frame and is excluded from these $13$ parts.

\textbf{Common body frame.}
The frame origin is at the torso, and its axes follow the full torso orientation, including roll, pitch, and yaw. Contact forces and linear and angular accelerations are rotated from the world frame into this frame. This transformation neither subtracts torso acceleration nor changes the measurement point on each rigid body. Projected gravity is computed separately in the pelvis frame by rotating the world-frame unit gravity vector $(0,0,-1)$ into that frame.

\textbf{Contact-force sign.}
We define $\mathbf F$ as the resultant contact force exerted by the environment on a robot body. Raw recordings $\mathbf F_{\mathrm{raw}}$ use the opposite convention, representing the force exerted by the robot on the environment, so $\mathbf F=-\mathbf F_{\mathrm{raw}}$. Reference and policy samples share the same raw sign convention.

\textbf{Acceleration and gravity.}
Linear and angular accelerations are taken from MuJoCo sensor readings at each rigid-body frame origin. Linear acceleration follows the specific-force convention, namely inertial acceleration minus gravitational acceleration. Reference collection and online training retain this reading without any additional gravity correction. Angular acceleration is retained directly and rotated into the common body frame.

\bibliographystyle{IEEEtran}
\bibliography{references}
\end{document}